\pdfoutput=1
\documentclass[letterpaper]{article} 
\usepackage[preprint]{aaai2027}  
\usepackage[hyphens]{url}  
\usepackage{graphicx} 
\usepackage{natbib}  
\usepackage{caption} 
\usepackage{algorithm}
\usepackage{algorithmic}

\usepackage{amsmath}
\usepackage{multirow}
\usepackage{amsfonts}
\usepackage{amsmath}
\usepackage{amsthm}
\usepackage{amssymb}

\usepackage[most]{tcolorbox}
\usepackage{mathtools,bm}

\newtheorem{proposition}{Proposition}

\usepackage{newfloat}
\usepackage{listings}
\DeclareCaptionStyle{ruled}{labelfont=normalfont,labelsep=colon,strut=off} 
\floatstyle{ruled}
\newfloat{listing}{tb}{lst}{}
\floatname{listing}{Listing}

\usepackage{booktabs}

\title{SG-GRPO: Spatially Guided Group-Relative Policy Optimization for GUI Agents}
\author{
    Chenxu Zhao\textsuperscript{\rm 1}\equalcontrib\thanks{Work done as an intern in ByteDance.},
    Zijun Wang\textsuperscript{\rm 2}\equalcontrib,
    Yu Liu\textsuperscript{\rm 3},\\
    Jianbo Yu\textsuperscript{\rm 4}\corresponding,
    Tianyu Wang\textsuperscript{\rm 3}\corresponding,
    Xiaobo Li\textsuperscript{\rm 2}\corresponding
}
\affiliations{
    \textsuperscript{\rm 1}College of Intelligent Robotics and Advanced Manufacturing, Fudan University, Shanghai, China\\
    \textsuperscript{\rm 2}ByteDance, Beijing, China\\
    \textsuperscript{\rm 3}Shanghai Center for Mathematical Sciences, Fudan University, Shanghai, China\\
    \textsuperscript{\rm 4}School of Microelectronics, Fudan University, Shanghai, China\\
    cxzhao24@m.fudan.edu.cn, wangzijun.123@bytedance.com, yuliu22@m.fudan.edu.cn,\\
    jb\_yu@fudan.edu.cn, wangtianyu@fudan.edu.cn, lixiaobo.cat@bytedance.com
}

\begin{document}

\maketitle

\begin{abstract}
Group-based reinforcement learning is attractive for graphical user interface (GUI) agents because it optimizes verifiable action rewards without a separately learned critic. However, on difficult GUI states, conventional full-response sampling often produces groups with insufficient reward variation, yielding vanishing relative advantages despite substantial generation cost. We introduce SG-GRPO, or \textbf{S}patially \textbf{G}uided \textbf{G}roup-\textbf{R}elative \textbf{P}olicy \textbf{O}ptimization, which exploits target bounding boxes as short, verifiable spatial prefixes. Its core Spatial Prefix Selection mechanism oversamples candidate prefixes, stratifies them by spatial utility, and allocates the full-completion budget to a quality-diverse subset. A complementary Redundancy-Aware Advantage Shaping mechanism penalizes unsuccessful samples that repeatedly occupy the same spatial modes. A spatial prefix interface and data pipeline enable reliable prefix construction and target-region validation. We evaluate SG-GRPO on AndroidControl and GUI-Odyssey, where it achieves the highest exact-match scores among compared methods on AndroidControl-High (79.2\%) and GUI-Odyssey (76.2\%). Ablation studies confirm the complementary contributions of SPS and RAA. Code will be released after publication.
\end{abstract}

\section{Introduction}

GUI agents aim to translate screenshots and natural-language goals into executable actions across mobile, desktop, and web environments. Recent multimodal large language models \citep{bai2023qwen,wang2024qwen2,bai2025qwen25vltechnicalreport} have enabled agents to plan multi-step interactions and ground interface elements. However, GUI control is unusually sensitive to small spatial and parametric errors: a response may be semantically plausible yet click a neighboring icon, select the wrong instance of a repeated widget, or produce an unexpected action argument. Effective training therefore requires feedback that is sensitive to both semantic correctness and spatial precision.

Recent GUI training pipelines combine supervised fine-tuning with reinforcement fine-tuning. Supervised fine-tuning provides grounding and action priors \citep{cheng2024seeclick,wu2024atlas,xu2024aguvis,qin2025ui}, while reinforcement fine-tuning optimizes policies against verifiable outcomes rather than reproducing every detail of a reference trajectory. In particular, Group Relative Policy Optimization (GRPO) estimates relative advantages by comparing multiple responses sampled for the same prompt without requiring a separate value model \citep{shao2024deepseekmath}. This objective has recently been adopted for GUI action prediction \citep{guo2025deepseek,lu2025ui,luo2025gui}, but its effectiveness depends on obtaining meaningful scalar-reward variation within each response group.


This dependency becomes problematic on difficult GUI states, where multiple complete rollouts may fail in similar ways. We call a group \emph{all-failure} when none of its complete rollouts achieves task success, and \emph{zero-signal} when all rollouts receive the same scalar training reward. These events are not equivalent: an all-failure group may still contain different partial rewards, whereas a zero-signal group provides no relative advantage even when its responses are partially correct. Simply increasing the number of complete rollouts can improve exploration, but it also increases the cost of full-response generation and evaluation without guaranteeing useful reward contrast under a fixed budget. The central challenge is therefore to construct more informative response groups from limited full-completion computation.

SG-GRPO addresses this challenge by exploiting an early spatial decision. For an action associated with a visible element, the policy first emits a bounding box and then generates the remaining reasoning, instruction, and executable action. This bounding box serves as a short \emph{spatial prefix} whose overlap with a target region can be evaluated before full response. We introduce \textbf{Spatial Prefix Selection (SPS)}, which oversamples candidate prefixes, uses their spatial utility to form diverse strata, and allocates the fixed full-completion budget across these candidates. The selected prefixes are then completed and optimized using the final reward; spatial utility determines which candidates receive complete computation rather than replacing the final task reward.

SPS can still select multiple unsuccessful responses that concentrate around the same erroneous spatial mode. To address this failure case, SG-GRPO incorporates \textbf{Redundancy-Aware Advantage Shaping (RAA)}, which applies a bounded penalty to unsuccessful responses whose predicted regions repeatedly overlap with other failed prefixes while leaving successful responses unaffected. A bounding-box-first action interface and an offline supervision pipeline provide the structured prefixes and verified target regions required by these mechanisms. The target regions are used only during training, and inference remains standard autoregressive decoding.


Our contributions are threefold:

\begin{itemize}
    \item \textbf{Spatially guided group-relative optimization.}
    We introduce SG-GRPO, which uses Spatial Prefix Selection to allocate a limited full-completion budget across verifiable spatial hypotheses and incorporates Redundancy-Aware Advantage Shaping to discourage repeated erroneous spatial patterns.

    \item \textbf{A spatial-prefix interface and a spatial prefix construction pipeline.}
    We establish a bounding-box-first action representation together with an offline construction method for constructing spatial prefixes.

    \item \textbf{A controlled empirical study.}
    We evaluate SG-GRPO on AndroidControl and GUI-Odyssey and achieve competitive results. In addition, we use controlled comparisons to separate the effects of the spatial-prefix interface, SPS, and RAA and analyze group-level training signals.
\end{itemize}

\section{Related Work}

\subsection{GUI Agents}

Recent research on GUI agents has focused on building general-purpose models that can reason over visual observations and produce executable actions across heterogeneous interfaces. Early systems such as WebPilot, SeeAct, and AppAgent combined foundation models with structured interface signals, including accessibility information and platform APIs, to support GUI interaction \citep{zhang2025webpilot,zheng2024gpt,zhang2025appagent}. More recent models, including SeeClick, OS-Atlas, Aguvis, and UI-TARS, explore unified visual-action modeling, explicit reasoning, and large-scale trajectory construction for mobile, desktop, and web environments \citep{cheng2024seeclick,wu2024atlas,xu2024aguvis,qin2025ui}. In addition, OS-Genesis and GUI-Xplore investigate autonomous interaction for expanding training experience and reducing reliance on manually collected trajectories \citep{sun2025genesis,sun2025gui}. These studies provide important foundations for GUI-agent modeling, reasoning, and data scaling.

\subsection{Reinforcement Learning for GUI Agents}

Reinforcement learning provides a complementary route for improving GUI agents beyond imitation learning by optimizing policies with environment-verifiable feedback. Existing studies investigate several directions, including autonomous or asynchronous interaction in DigiRL and DistRL, scalable GUI-agent training in AgentCPM-GUI, and experience reuse or credit assignment in ARPO and GiGPO \citep{bai2024digirl,wang2024distrl,zhang2025agentcpm,lu2025arpo,feng2025group}. Inspired by rule-verifiable reinforcement learning, UI-R1, GUI-R1, and InfiGUI-R1 apply GRPO-style objectives to GUI action prediction using executable or spatially informed rewards \citep{shao2024deepseekmath,lu2025ui,luo2025gui,liu2025infigui}. Other methods improve GUI-specific feedback through geometric reward modeling, spatial distribution constraints, or self-supervised transitions \citep{zhou2025gui,tang2025gui,gao2025gui}, while GCPO introduces additional guidance when ordinary response groups fail to provide sufficient contrast \citep{wu2025gcpo}. These approaches improve reward construction, trajectory utilization, or group-level optimization, but they generally treat the complete response as the basic unit of sampling and evaluation. SG-GRPO instead uses a short spatial prefix as an early decision point: it oversamples candidate prefixes, stratifies them by spatial utility, and allocates the fixed suffix budget across selected candidates. The final optimization remains based on final rule-based rewards, while the complementary RAA mechanism adjusts the advantages of unsuccessful samples that repeatedly occupy redundant spatial modes.

\section{Method}
\label{sec:method}

\subsection{Overview}
\label{sec:method-overview}
\begin{figure*}[htbp]
    \centering
    \includegraphics[width=0.95\linewidth]{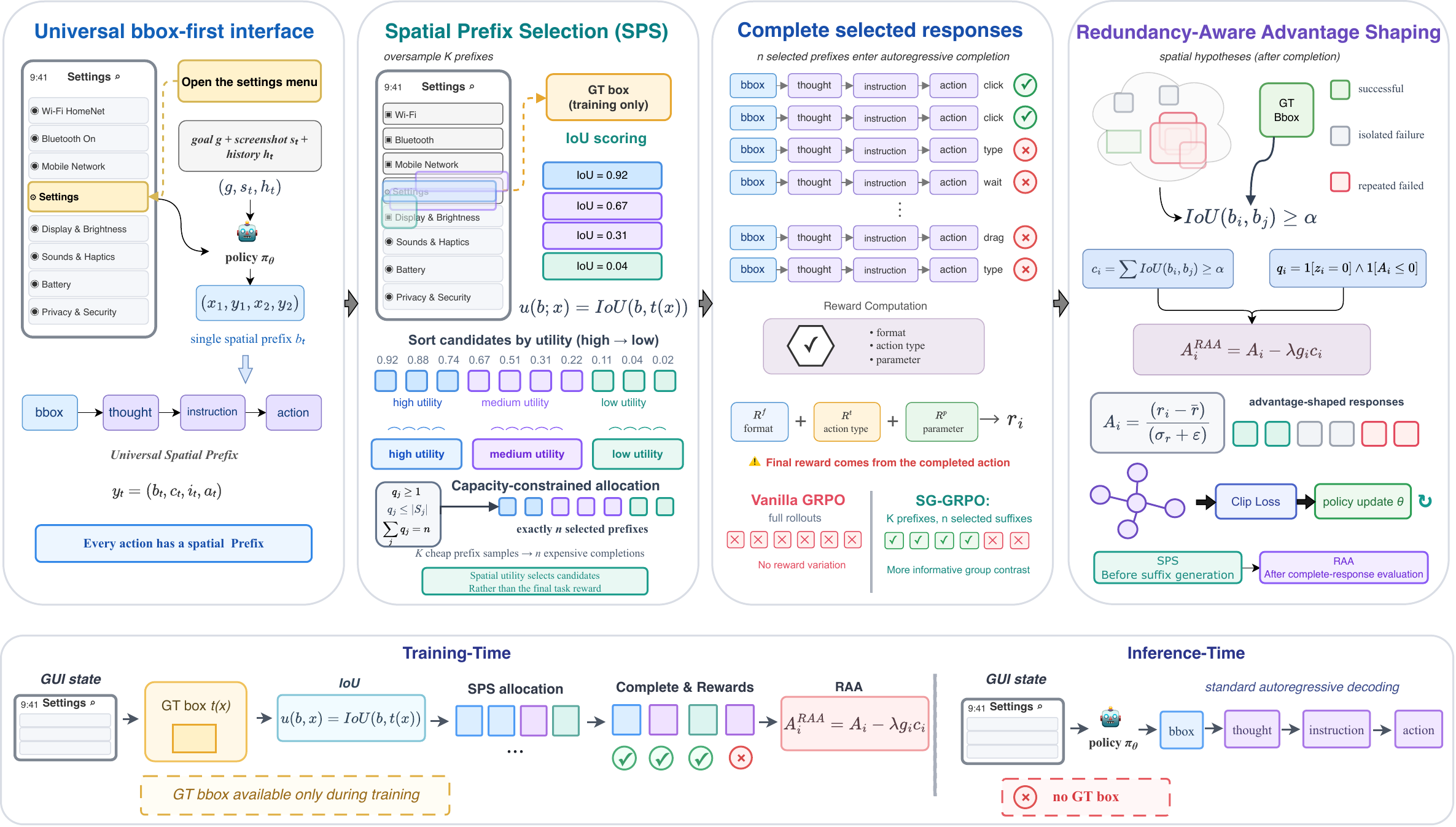}
    \caption{Overview of SG-GRPO. During training, SPS allocates the fixed complete-rollout budget across spatially diverse prefixes, while RAA reshapes the advantages of redundant unsuccessful responses.}
    \label{fig:sg-grpo-overview}
\end{figure*}

We consider reinforcement fine-tuning for GUI agents that map a user goal, a screenshot, and an interaction history to an executable action. Because group-relative optimization relies on reward differences among responses sampled for the same input, difficult GUI states may produce groups of similar failures with little reward variation, making the fixed complete-rollout budget inefficient.

We introduce \textbf{Spatially Guided Group-Relative Policy Optimization (SG-GRPO)}, which generates a spatial prefix before the remaining reasoning and action tokens. During training, \textbf{Spatial Prefix Selection (SPS)} oversamples bounding-box prefixes, estimates their spatial utility using IoU with ground-truth boxes, and allocates the complete-rollout budget across diverse spatial strata. After the selected prefixes are completed and evaluated, \textbf{Redundancy-Aware Advantage Shaping (RAA)} reduces the advantage of unsuccessful responses that repeatedly occupy the same erroneous spatial mode. Figure~\ref{fig:sg-grpo-overview} summarizes this training procedure; the following subsections formalize the spatial-prefix interface, describe the supervision construction pipeline, and detail SPS and RAA. At inference time, SG-GRPO uses standard autoregressive decoding without ground-truth boxes.

\subsection{Problem Formulation and Spatial Prefix Interface}
\label{sec:spatial-interface}

\paragraph{Problem formulation.}
We model a GUI interaction step as a partially observed decision problem. At step $t$, the policy receives
\begin{equation}
    x_t=(g,s_t,h_t),
    \label{eq:sg-input}
\end{equation}
where $g$ is the user goal, $s_t$ is the current screenshot, and $h_t$ is the available interaction history. The policy produces a structured response
\begin{equation}
    y_t=(b_t,c_t,i_t,a_t),
    \label{eq:sg-output}
\end{equation}
where $b_t$ is a single spatial prefix generated for every action, $c_t$ is reasoning conditioned on that prefix, $i_t$ is a textual instruction, and $a_t$ is an executable action. The response is serialized in the following order:
\begin{equation}
    \langle\mathrm{bbox}\rangle
    \;\rightarrow\;
    \langle\mathrm{thought}\rangle
    \;\rightarrow\;
    \langle\mathrm{instruction}\rangle
    \;\rightarrow\;
    \langle\mathrm{action}\rangle.
    \label{eq:sg-serialization}
\end{equation}

The executable action at time $t$ is represented as
$a_t=(\alpha_t,\delta_t)$, where $\alpha_t$ denotes the action type and
$\delta_t$ contains its parameters. The supported action types and their
corresponding parameter schemas are summarized in Appendix.
Regardless of the action type, each action generates the shared prefix $b_t$,
while its action-specific parameters are encoded in $\delta_t$ according to
the schema of $\alpha_t$.

We distinguish task success from the scalar signal used for optimization. Let $z_i\in\{0,1\}$ denote the binary task-success indicator for completed response $i$, and let $r_i\in\mathbb{R}$ denote its scalar training reward. A failed task may still receive partial scalar reward for valid formatting, action type, or action parameters. For a response group $\mathcal{G}$ of size $n$, we therefore define an \emph{all-failure} group by $\max_{i\in\mathcal{G}}z_i=0$, a \emph{zero-signal} group by
\begin{equation}
    \operatorname{Var}_{i\in\mathcal{G}}(r_i)=0,
    \label{eq:zero-signal}
\end{equation}
and a \emph{hard-zero-signal} group as the intersection of these two events. This distinction is essential: task failure and the absence of a trainable relative signal are not equivalent when the reward is graded.

\paragraph{Universal spatial prefix interface.}
We define the spatial prefix using a fixed single-box representation in image coordinates:
\begin{equation}
    b=(x_1,y_1,x_2,y_2),
    \qquad x_1\leq x_2,\quad y_1\leq y_2.
    \label{eq:box-format}
\end{equation}
This fixed syntax makes the prefix independently parseable and verifiable before the remaining response fields are generated. The parser checks the tag order, coordinate range, coordinate ordering, and the requirement that exactly one box is present. Invalid outputs are rejected by the schema validator rather than being silently modified.

The box has action-dependent semantics while retaining the same representation. For actions with explicit spatial interactions, such as \texttt{click}, it identifies the relevant interaction region. For actions without an explicit spatial manipulation, such as \texttt{wait}, it encodes action-relevant visual evidence, for example, the expected region of an element that has not yet appeared. Thus, the prefix represents either an interaction target or an action-relevant visual state, depending on the action schema.

For each training example $x$, the offline data pipeline provides a single verified target box, denoted by
\begin{equation}
    t(x),
    \label{eq:target-box}
\end{equation}
whose construction is described in followed section~\ref{sec:data-pipeline}. For a valid candidate prefix $b$, its spatial utility is defined as
\begin{equation}
    u(b;x)=\operatorname{IoU}(b,t(x)).
    \label{eq:spatial-utility}
\end{equation}
The target box is used only during training: SPS uses $u(b;x)$ to select prefixes for suffix completion, whereas RAA later uses pairwise prefix overlap to measure spatial redundancy. At inference time, $t(x)$ is unavailable and the policy performs standard autoregressive decoding.
\subsection{Offline Construction of Spatial Prefix}
\label{sec:data-pipeline}
\begin{figure}[htbp]
    \centering
    \includegraphics[width=0.85\linewidth]{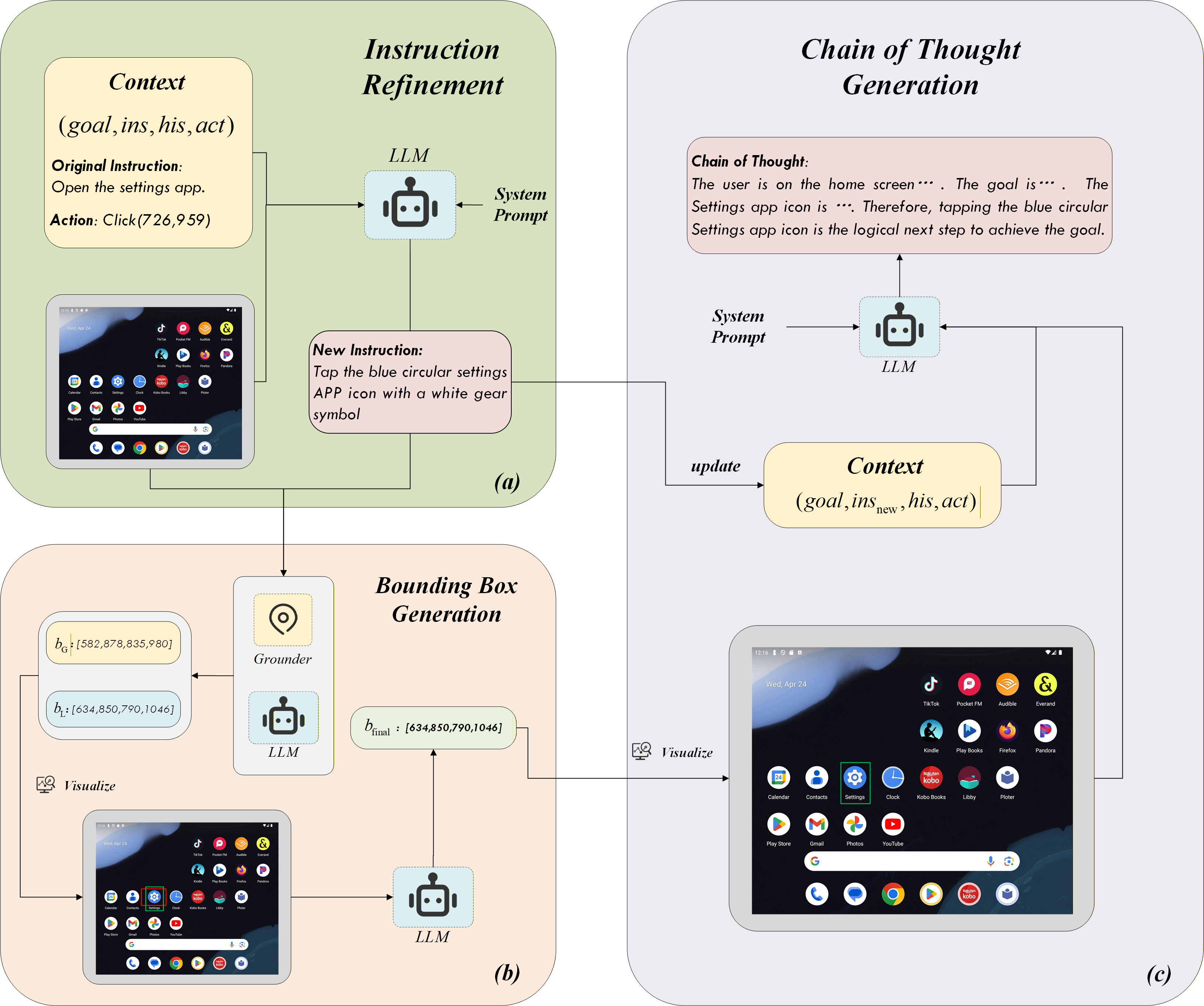}
    \caption{Offline construction of spatial prefixes.}
    \label{fig:spatial-prefix-pipeline}
\end{figure}

The spatial-prefix interface uses three signals: an action-consistent instruction, a verified spatial target, and a reasoning trace. Because GUI datasets rarely provide all three signals for the same example, we construct them offline from grounding annotations and episode records, as shown in Figure~\ref{fig:spatial-prefix-pipeline}. Together, these sources provide visual regions, task context, and executable actions. We represent each record as
\begin{equation}
    d=(g,s,h,\tilde{i},a),
    \label{eq:raw-record}
\end{equation}
where $g$, $s$, $h$, $\tilde{i}$, and $a$ denote the goal, screenshot, interaction history, original instruction, and recorded action, respectively.

We construct each training example in three stages. First, an instruction refiner rewrites the original instruction using the offline context:
\begin{equation}
    i^{*}=\mathcal{R}(g,s,h,\tilde{i},a),
    \label{eq:instruction-refinement}
\end{equation}
where $\mathcal{R}$ is a teacher-side refinement model.

Second, a grounding model and a large language model generate candidate regions from the screenshot and the refined instruction:
\begin{equation}
    b_{\mathrm{G}}=\mathcal{G}(s,i^{*}),
    \qquad
    b_{\mathrm{L}}=\mathcal{L}(s,i^{*}).
    \label{eq:box-candidates}
\end{equation}
We render these candidates on the screenshot and pass them to a verifier, which selects or corrects the target using the action context:
\begin{equation}
    t(x)=\mathcal{V}\!\left(
    s,i^{*},a,
    \operatorname{Render}(s,b_{\mathrm{G}},b_{\mathrm{L}})
    \right).
    \label{eq:verified-target}
\end{equation}
The verifier output $t(x)$ is the target used for training. For spatial actions, it identifies the region to interact with; for other actions, it follows the corresponding routing rule. The recorded action is used only during offline construction, for refinement and routing, and is not provided at inference time.

Finally, a synthesis model generates a reasoning trace from the offline context, refined instruction, and verified target:
\begin{equation}
    c^{*}=\mathcal{C}(g,s,h,i^{*},t(x),a),
    \label{eq:cot-synthesis}
\end{equation}
where $\mathcal{C}$ is the synthesis model. The final training example is
\begin{equation}
    y^{*}=\big(t(x),c^{*},i^{*},a\big),
    \label{eq:processed-example}
\end{equation}
which follows the policy's bbox--reasoning--instruction--action order.

\subsection{Spatial Prefix Selection}
\label{sec:sps}

\paragraph{Motivation.}
Complete GUI responses combine visual grounding, reasoning, instruction generation, action decoding, and evaluation. Generating more complete responses therefore increases cost across all of these stages, while still providing no guarantee that a group contains a useful spatial hypothesis. Because the bbox is emitted before the remaining response, it provides a short intermediate decision that can be evaluated before suffix generation. SPS uses this asymmetry to spend complete-rollout computation on a diverse set of spatially grounded candidates.

\paragraph{Candidate generation and stratification.}
For an input $x$, SPS first samples $K$ prefixes from the behavior policy:
\begin{equation}
    \mathcal{B}_K=\{b^{(1)},\ldots,b^{(K)}\},
    \qquad
    b^{(k)}\sim\pi_{\theta_{\mathrm{old}}}(b\mid x).
    \label{eq:sps-prefix-sampling}
\end{equation}
For each valid prefix, it computes $u_k=u(b^{(k)};x)$ using Eq.~\eqref{eq:spatial-utility}. Let $J$ be a fixed hyperparameter satisfying $1\leq J\leq\min(K,n)$. After sorting all candidates in descending order of utility, SPS initializes $K$ singleton strata in the sorted order and repeatedly merges adjacent strata until exactly $J$ non-empty strata remain. At each iteration, for every adjacent pair $(\mathcal{S}_j,\mathcal{S}_{j+1})$, we compute
\begin{equation}
    \bar{u}_j=\frac{1}{|\mathcal{S}_j|}
    \sum_{b\in\mathcal{S}_j}u(b;x),
    \qquad
    \Delta_j=|\bar{u}_j-\bar{u}_{j+1}|.
    \label{eq:sps-stratum-gap}
\end{equation}
SPS merges the adjacent pair with the smallest $\Delta_j$, breaking ties by the fixed left-to-right stratum order. The resulting strata $S_1,\ldots,S_J$ are therefore non-empty
contiguous intervals in the sorted utility list. The
adjacency-constrained merging yields a deterministic,
order-preserving stratification that groups candidates with similar
utility values.


\paragraph{Capacity-constrained exact-budget allocation.}
Let $q_j$ denote the number of complete suffixes allocated to stratum $\mathcal{S}_j$. SPS enforces
\begin{equation}
    q_j\geq 1,\qquad
    q_j\leq |\mathcal{S}_j|,\qquad
    \sum_{j=1}^{J}q_j=n,
    \label{eq:sps-budget-constraints}
\end{equation}
where $J\leq n$. The corresponding proportional target for stratum
$S_j$ is $n|S_j|/K$. We initialize $q_j=1$ for every non-empty stratum and allocate the remaining $n-J$ slots using a deterministic largest-deficit rule. At each step, among strata with remaining capacity, we select the stratum with the largest deficit
\begin{equation}
    d_j=n\frac{|\mathcal{S}_j|}{K}-q_j,
    \label{eq:sps-deficit}
\end{equation}
breaking ties by the fixed stratum order. The procedure terminates after exactly $n$ prefixes have been selected.  As shown in
Appendix, conditional on the
fixed strata, this rule returns a feasible integer allocation that
minimizes the squared deviation from the proportional targets.

The selected set $\mathcal{B}_{\mathrm{sel}}$ therefore satisfies $|\mathcal{B}_{\mathrm{sel}}|=n$. Only these prefixes are completed to produce suffixes $v_i$ and complete responses $y_i=(b_i,v_i)$. The final reward is computed from each complete response, not from the spatial utility $u(b_i;x)$. Spatial utility determines which candidates receive expensive completion; semantic and action correctness determine the optimization reward. The capacity constraints in Eq.~\eqref{eq:sps-budget-constraints} make the total rollout cost explicit and prevent the over-allocation issue of an unconstrained rounding rule.

\paragraph{Finite-budget interpretation.}
SPS is a finite-budget proposal mechanism. Because it allocates at least one completion to each utility stratum, the selected-prefix distribution can differ from the marginal policy distribution $\pi_\theta(b\mid x)$. We therefore treat this finite-sample proposal shift as part of the compute--signal trade-off and do not claim that SPS is an unbiased replacement for vanilla on-policy GRPO. 

\subsection{Redundancy-Aware Advantage Shaping}
\label{sec:raa}

\paragraph{Motivation.}
SPS increases access to spatially promising candidates, but a selected group can still concentrate around one spatial mode. When several unsuccessful responses repeatedly predict the same incorrect region, the policy is exhibiting a repeated spatial error rather than an isolated failure. RAA converts this concentration into a bounded correction to the relative advantage while leaving successful responses unaffected.

\paragraph{Spatial redundancy.}
After the selected prefixes are completed and evaluated, let $b_i$ be the prefix associated with response $i$. The overlap count of its spatial prefix is
\begin{equation}
    c_i=\sum_{j\in\mathcal{G},\;j\neq i}
    \mathbf{1}\!\left[\operatorname{IoU}(b_i,b_j)\geq\alpha\right],
    \label{eq:raa-count}
\end{equation}

\paragraph{Gated advantage correction.}
We first compute the group-relative advantage from the scalar rewards:
\begin{equation}
    A_i=\frac{r_i-\bar r}{\sigma_r+\varepsilon_{\mathrm{norm}}},
    \qquad
    \bar r=\frac{1}{n}\sum_{i=1}^{n}r_i,
    \label{eq:base-advantage}
\end{equation}
where $\sigma_r$ is the within-group reward standard deviation. When $\sigma_r=0$, the implementation uses the standard zero relative-advantage convention before applying RAA. Let $z_i$ be the binary task-success indicator. RAA applies its correction only to unsuccessful responses with non-positive original advantage:
\begin{equation}
    g_i=\mathbf{1}[z_i=0]\mathbf{1}[A_i\leq 0],
    \label{eq:raa-gate}
\end{equation}
\begin{equation}
    A_i^{\mathrm{RAA}}=A_i-\lambda g_ic_i,
    \label{eq:raa-advantage}
\end{equation}
where $\lambda\geq 0$ is the penalty coefficient. A successful response is never penalized for being spatially close to another response. An unsuccessful response with an isolated prefix receives little or no redundancy penalty, whereas an unsuccessful response in a repeatedly occupied region receives a stronger negative correction.

RAA is applied after complete-response reward computation. It does not replace the task reward, use spatial utility to declare correctness, or alter the benchmark success evaluator. Its sole role is to shape the policy-gradient signal associated with repeated unsuccessful spatial modes. Further formal analyses of the exact-budget allocation and controlled utility-space proposal shift of SPS, together with the bounded advantage correction and signal-recovery properties of RAA, are provided in Appendix.

\subsection{Reward and Optimization Objective}
\label{sec:reward-objective}

\paragraph{Schema-specific reward evaluation.}
All action types use the common spatial-prefix schema together with an action-specific suffix schema. The validator checks the prefix and the remaining action fields jointly, so that every action type is evaluated under the same prefix protocol while retaining its own parameter constraints.

For a completed response, we compute a format reward $R_f$, an action-type reward $R_t$, and an action-parameter reward $R_p$. The format reward is given when the response satisfies the proposed schema. The action-type reward is
\begin{equation}
    R_t=\mathbf{1}[\alpha_{\mathrm{pred}}=\alpha_{\mathrm{gt}}].
    \label{eq:action-type-reward}
\end{equation}
The parameter reward is action dependent. For point-targeting actions, we use
\begin{equation}
    R_{\mathrm{coord}}=
    \mathbf{1}\!\left[(x_{\mathrm{pred}},y_{\mathrm{pred}})\in B_{\mathrm{gt}}\right],
    \label{eq:coordinate-reward}
\end{equation}
for text input we use a thresholded token-level F1 score,
\begin{equation}
    R_{\mathrm{text}}=\mathbf{1}\!\left[\operatorname{F1}\geq\tau_{\mathrm{text}}\right],
    \label{eq:text-reward}
\end{equation}
and for directional actions we use
\begin{equation}
    R_{\mathrm{dir}}=\mathbf{1}[d_{\mathrm{pred}}=d_{\mathrm{gt}}].
    \label{eq:direction-reward}
\end{equation}
The action-specific parameter reward $R_p$ is selected by the action-specific reward table. The scalar reward supplied to GRPO is
\begin{equation}
    r_i=
    \begin{cases}
    \omega_f R_f \!+\!(1\!-\!\omega_f)(\omega_t R_t\!+\!\omega_p R_p), & R_f=1,\\
    0, & R_f=0,
    \end{cases}
    \label{eq:scalar-reward}
\end{equation}
where $\omega_f,\omega_t,\omega_p$ are fixed non-negative weights, with $\omega_t+\omega_p=1$ under the current reward design. The benchmark success indicator $z_i$ is computed separately by the final action or environment evaluator and is not substituted by $r_i$.

\paragraph{Policy objective.}
We optimize SG-GRPO with the standard clipped GRPO objective, using the
RAA-adjusted advantage $\tilde A_i\triangleq A_i^{\mathrm{RAA}}$. Let
$\mathcal{M}_i$ denote the response-token positions included in the loss,
and define the token-level likelihood ratio as
\begin{equation}
    \eta_{i,\ell}(\theta)=
    \frac{\pi_\theta(y_{i,\ell}\mid x,y_{i,<\ell})}
    {\pi_{\theta_{\mathrm{old}}}(y_{i,\ell}\mid x,y_{i,<\ell})}
\end{equation}
The policy loss is
\begin{equation}
\begin{split}
    \mathcal{L}_{\mathrm{policy}}(\theta)
    =-\frac{1}{n} & \sum_{i=1}^{n} 
    \frac{1}{|\mathcal{M}_i|}
    \sum_{\ell\in\mathcal{M}_i}
    \min\Big(\eta_{i,\ell}(\theta)\tilde A_i,\\
    &\operatorname{clip}(\eta_{i,\ell}(\theta),1-\epsilon,1+\epsilon)
    \tilde A_i\Big) \!+\! \beta_{\mathrm{KL}}\mathcal{L}_{\mathrm{KL}}.
\end{split}
    \label{eq:sg-grpo-policy}
\end{equation}
where $\epsilon$ is the clipping coefficient.



\section{Experiments}
\label{sec:experiments}

\begin{table*}[htbp]
\centering
\begin{tabular}{l cc cc cc}
\toprule
\multirow{2}{*}{\textbf{Models}} & \multicolumn{2}{c}{\textbf{AndroidControl-High}} & \multicolumn{2}{c}{\textbf{AndroidControl-Low}} & \multicolumn{2}{c}{\textbf{GUI-Odyssey}} \\
\cmidrule(lr){2-3} \cmidrule(lr){4-5} \cmidrule(lr){6-7}
 & TM & EM & TM & EM & TM & EM\\
\midrule
InfiGUI-R1-3B \citep{liu2025infigui} & 82.7 & \textbf{74.4} & \textbf{96.0} & \textbf{93.2} & - & - \\
Qwen2.5-VL-7B \citep{bai2025qwen25vltechnicalreport} & \underline{75.1} & 62.9 & \underline{94.1} & 85.0 &  59.5 & 46.3 \\
GUI-R1-7B \citep{luo2025gui} & 71.6 & 51.7 & 85.1 & 66.5 & 43.6 & 38.8 \\
UI-R1-7B \citep{lu2025ui} & - & - & 89.2 & 70.8 & - & -  \\
UI-TARS-7B* \citep{qin2025ui} & 81.6 & 74.4 & 95.2 & 91.8 &  86.1 & 67.9 \\
OS-Genesis-7B \citep{sun2025genesis} & 65.9 & 44.4 & 90.7 & 74.2 &  11.7 & 3.63 \\
OS-Atlas-7B \citep{wu2024atlas}   &  70.4 & 56.5 & 73.0 & 67.3 & - & - \\
Aguvis-7B \citep{xu2024aguvis}     & 65.6 & 54.2 & 93.9 & 89.4 &  26.7 & 13.5 \\
OdysseyAgent \citep{lu2025guiodyssey}  & 58.8 & 32.7 & 65.1 & 39.2 &  \textbf{90.8} & \underline{73.7} \\

AgentCPM-GUI* \citep{zhang2025agentcpm} & 77.7 & 69.2 & 94.4 & 90.2 &  90.9 & 75.0 \\
\midrule
SG-GRPO (Ours) & \textbf{85.1} & \textbf{79.2} & 93.2 & \underline{89.8} &  \underline{89.0} & \textbf{76.2} \\
\bottomrule
\end{tabular}
\caption{
Step-level action prediction on two GUI-agent benchmarks, reported as Type Match (TM) and Exact Match (EM). Bold and underlined values indicate the best and second-best results. Asterisks(*) mark technical reports whose models use private continual-pretraining data; these results are excluded from the comparison. A dash(-) indicate unreported results.
}
\label{tab:main-random}
\end{table*}




\subsection{Experimental Setup}
\label{sec:experimental-setup}

We evaluate SG-GRPO on AndroidControl and GUI-Odyssey
\citep{li2024effects,lu2025guiodyssey}. To ensure fair comparisons, all
controlled variants use the same base model, action space, reward function, optimizer, evaluator and other common settings. We use two training protocols, Random and Hard, while keeping the benchmark evaluation sets fixed; the protocols differ only in the distribution of examples used for reinforcement fine-tuning. Both protocols use matched training budgets.

The Random protocol samples representative training examples and serves
as the main setting for comparison with existing methods. The Hard
protocol is reserved for controlled ablations and mechanism analysis. We
construct it using the SFT checkpoint (Qwen2.5-VL-7B-Instruct
\citep{bai2025qwen25vltechnicalreport} as base model): for each training example $x$, we
generate $K$ rollouts, score them with the scalar reward
defined in Section~\ref{sec:reward-objective} Method, and compute the task-success rate:
\begin{equation}
    \hat{s}(x)=\frac{1}{K}
    \sum_{k=1}^{K}
    \mathbf{1}\left[r^{(k)}(x)=1\right].
    \label{eq:hard-sample-rate}
\end{equation}
Let $n$ denote the number of completed responses in each training group.
We retain examples satisfying $\hat{s}(x)\leq n/K$.
With $K=64$ and $n=8$, this selects examples for which at
most $n=8$ SFT rollouts achieve reward one, thereby concentrating the
analysis on difficult, low-signal cases. The filtering uses only the SFT
checkpoint and training data; no held-out evaluation examples are used.

For reinforcement fine-tuning, SG-GRPO oversamples $K=64$ spatial
prefixes, partitions them into $J=4$ utility strata, and fully completes
$n=8$ selected prefixes per group. We set the spatial redundancy threshold to $\alpha=0.2$ and the RAA coefficient to $\lambda=0.1$. All remaining optimization and training settings are kept fixed across the compared variants. Because the Hard protocol changes the training
distribution, its absolute scores are interpreted within that protocol;
comparisons with Random focus on the corresponding experimental purpose
rather than on absolute performance.

We construct our training corpus from GUI Odyssey \citep{lu2025guiodyssey}, AndroidControl \citep{li2024effects}, Aguvis \cite{xu2024aguvis}, and AitW \citep{52721}. To further enrich the diversity of grounding supervision, we incorporate additional grounding-oriented datasets, including Aria-UI \citep{yang2025aria}, SeeClick \cite{cheng2024seeclick}, Widget Captions \citep{li2020widget}, RefExp \citep{bai2021uibert_ref_exp} and OmniAct \citep{kapoor2024omniact}. Detailed information about the SFT and RFT data, including their composition and statistics, as well as the complete experimental settings, is provided in the appendix.

We report Type Match (TM) and Exact Match (EM) for step-level action
prediction. For mechanism analysis, we additionally report metrics that
measure the recovery of informative group-level signals and the spatial
redundancy of unsuccessful prefixes. These diagnostics are used alongside
within-protocol ablations to distinguish the effects of the spatial-prefix
interface, SPS, and RAA.
\subsection{Main Comparison on Randomly Sampled Data}
\label{sec:main-random}

This experiment evaluates whether SG-GRPO provides competitive overall
performance under a representative data distribution. We compare against
recent GUI-agent methods including some models that use large-scale private data to continually pretrain their base models. External results are either reproduced under the same evaluator or reported in the original paper.

As shown in Table~\ref{tab:main-random}, our method achieves the best performance on AndroidControl-High, reaching 85.1\% TM and 79.2\% EM. Compared with AgentCPM-GUI, it improves TM and EM by 7.4 and 10.0, respectively. It also outperforms UI-TARS by 3.5\% TM and 4.8\% EM. On AndroidControl-low, our method obtains 93.2\% TM and 89.8\% EM. Although these results are slightly below those of the strongest baseline, UI-TARS and InfiGUI-R1, they remain competitive and improve the EM of the base Qwen2.5-VL-7B model by 4.8\%.

On GUI-Odyssey, our method achieves 89.0\% TM and 76.2\% EM. While its TM is slightly lower than those of AgentCPM-GUI and OdysseyAgent, its EM is the best among all listed methods, exceeding AgentCPM-GUI and OdysseyAgent by 1.2\% and 2.5\%, respectively. Overall, these results show consistent gains across benchmarks and metrics, with particularly strong exact-action prediction on GUI-Odyssey.

\subsection{Ablation and Mechanism Analysis on Hard Data}
\label{sec:ablation-hard}
Because Hard targets difficult examples and differs from the benchmark
distribution, its absolute scores should not be compared with Table~\ref{tab:main-random}.
We therefore use within-protocol differences to assess SPS and RAA on
AndroidControl-High.

The ablation results in Table~\ref{tab:ablation-hard} show that both SPS
and RAA contribute to the final performance. Compared with standard GRPO,
Spatial-prefix GRPO improves TM by 1.0\%, while its EM
remains unchanged, suggesting that the spatial-prefix interface alone
provides only a limited improvement. Adding the remaining components leads to a substantially larger gain: the full SG-GRPO improves over Spatial-prefix GRPO by 3.4\% TM and 6.9\% EM. Thus, the main gains come
from the algorithmic components, while data construction supplies the
bounding-box supervision required by SG-GRPO.

Removing SPS reduces the performance of the full model by 3.2\% TM 
and 3.2\% EM, whereas removing RAA causes reductions of 1.5\% and 1.7\%, respectively. Thus, both components provide positive marginal gains, and
SPS has the larger marginal effect on the final scores under the Hard
protocol. At the same time, the additional improvement obtained from RAA
shows that spatial-prefix sampling alone is insufficient. The full model
achieves the best performance across all variants, supporting the
complementary design of SPS and RAA.

\begin{table}[htbp]
\centering

\begin{tabular}{lccccc}
\toprule
Variant & High-TM $\uparrow$ & High-EM $\uparrow$ \\
\midrule
GRPO & 74.3 & 64.9 \\
Spatial-prefix GRPO & 75.3 & 64.9 \\
SG-GRPO w/o SPS & 75.5 & 68.6  \\
SG-GRPO w/o RAA & 77.2 & 70.1 \\
\textbf{Full SG-GRPO} & 78.7 & 71.8\\
\bottomrule
\end{tabular}
\caption{
Ablation on AndroidControl-High under the Hard protocol. Spatial-prefix GRPO uses the proposed interface and constructed by the proposed pipeline; GRPO uses the standard thought--instruction--action order.}
\label{tab:ablation-hard}
\end{table}


\subsection{Signal Recovery and Computational Cost}
\label{sec:prefix-signal}
\begin{figure}[htbp]
    \centering
    \includegraphics[width=1\linewidth]{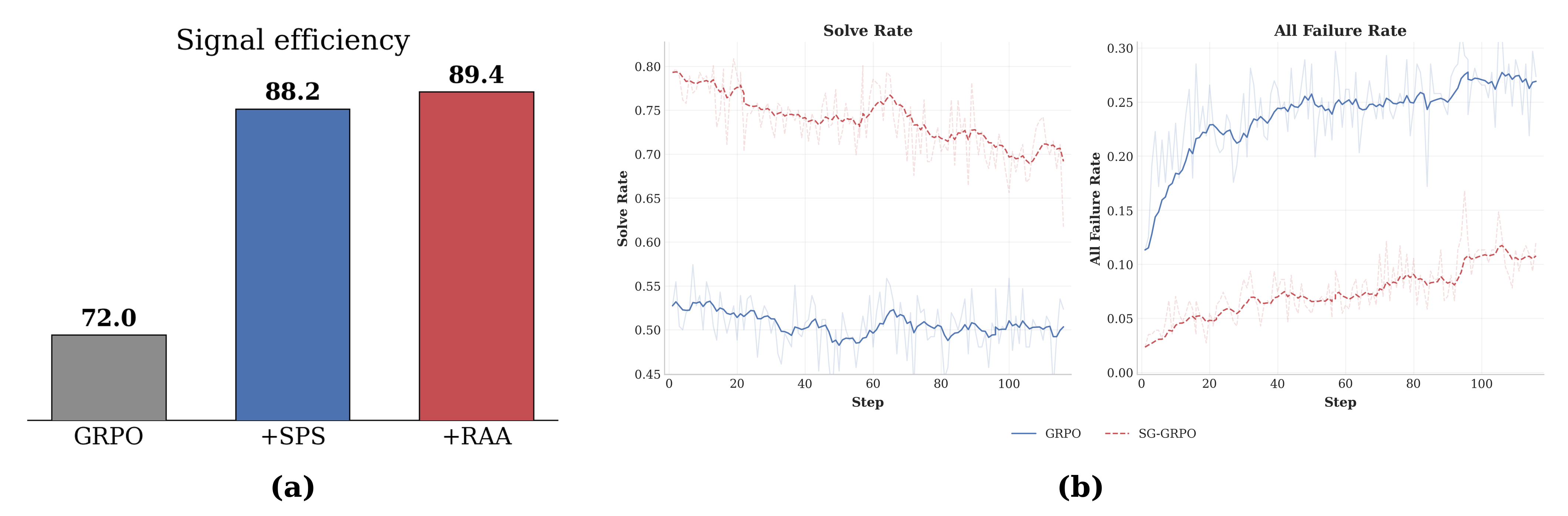}
    \caption{Signal quality and training dynamics on the difficult rollout set. (a) Fraction of examples yielding an informative within-group reward signal for GRPO, GRPO with Spatial Prefix Selection (+SPS), and the full SG-GRPO (+RAA). (b) Within-group solve rate (left) and all-failure rate (right) throughout training.}
    \label{fig:analysis}
\end{figure}
\paragraph{Signal Efficiency Analysis.}
Figure~\ref{fig:analysis} analyzes the quality of training signals on difficult rollouts. 
On the same hard set collected from SFT rollouts, the fraction of examples yielding an informative signal increases from $72.0\%$ for GRPO to $88.2\%$ with +SPS and $89.4\%$ with +RAA, corresponding to gains of $16.2$ and $17.4$ percentage points, respectively. 
Consistently, SG-GRPO maintains a higher within-group solve rate throughout training (approximately $0.70$--$0.78$ vs.\ $0.48$--$0.53$ for GRPO) and a lower all-failure rate (approximately $0.03$--$0.11$ vs.\ $0.11$--$0.28$). 
These results show that our method converts more difficult rollouts into informative groups while reducing zero-signal updates, thereby providing denser and more reliable training signals.

\paragraph{Computational Cost.}
\label{sec:cost-analysis}
SPS introduces additional computation only during reinforcement-learning
rollouts. For each training group, it samples $K$ bounding-box prefixes,
each containing approximately 15 tokens, while only the selected $n$
prefixes are completed into full responses. The additional prefix-only
tokens do not incur extra policy-loss evaluations, optimizer updates, or
backward passes, and RAA requires no additional sampling or model
generation. Under matched model, data, optimization, and hardware
settings, SG-GRPO increases total GPU time by approximately 5--10\%
compared with GRPO. This overhead is substantially smaller than directly
generating $K$ complete rollouts, since SG-GRPO avoids decoding the
reasoning, instruction, and action suffixes for the unselected prefixes.

At inference time, SG-GRPO uses the same standard autoregressive decoding
procedure as the base model, without ground-truth boxes or prefix
selection. Therefore, it introduces no additional inference-time
generation or memory overhead.

\section{Conclusion and Discussion}
\label{sec:conclusion}
We presented SG-GRPO, a training-time framework for improving within-group
reward signals in group-relative reinforcement learning for difficult GUI
states. Spatial Prefix Selection (SPS) allocates scarce full-response
computation across diverse spatial hypotheses, while Redundancy-Aware Advantage
Shaping (RAA) suppresses repeated unsuccessful spatial modes. On AndroidControl
and GUI-Odyssey, SG-GRPO achieves the best exact-match performance on
AndroidControl-High and GUI-Odyssey, and ablations show complementary gains
beyond the spatial-prefix interface alone.

The main limitations are the proposed shift introduced by SPS, the dependence on the offline target quality, and the offline step-level evaluation setting. Limited computational resources also prevented a comprehensive study of hyperparameter sensitivity; results may vary with parameters such as prefix budget and penalty coefficient. Future work should study these factors with larger-scale data and extend training to online, trajectory-level tasks.

\bibliography{aaai2027}

\clearpage
\appendix
\twocolumn[\begin{center}\LARGE\bfseries Appendix\end{center}\vspace{1em}]

\section{Action Space Design}
The destail design of action space is shown in Tabel~\ref{tab:action space}
\begin{table*}[htbp]
    \centering
    \begin{tabular}{cccc}
    \toprule
    Action & Parameter & Description & Format \\
    \midrule
    click & $(x_1, y_1)$ & Click at $(x_1, y_1)$ & $click(start\_box='(x_1, y_1)')$ \\
    long\_press & $(x_1, y_1)$ & Long Press at $(x_1, y_1)$  & $long\_press(start\_box='(x_1,y_1)')$ \\
    type & $text$ to type & Type $text$ into the target input box  & $type(content='text')$ \\
    swipe & $[(x_1, y_1), (x_2, y_2)]$ & Swipe screen from $(x_1, y_1)$ to $(x_2, y_2)$ & $swipe(start\_box='(x_1, y_1)', end\_box='(x_2,y_2)')$ \\
    press\_home & - & Return to home & $press\_home()$ \\
    press\_back & - & Return to last page & $press\_back()$ \\
    press\_enter & - & Confirm & $press\_enter()$ \\
    drag & $[(x_1,y_1), (x_2, y_2)]$ & Drag element from $(x_1, y_1)$ to $(x_2, y_2)$  & $drag(start\_box='(x_1,y_1)', end\_box='(x_2,y_2)')$ \\
    wait & - & Wait for a few seconds & $wait()$ \\
    finished & - & Finish the task & $finished()$ \\
    open\_app & name of app & Open the target app & $open\_app(app\_name='')$ \\
    \bottomrule
    \end{tabular}
    \caption{Action Space Design}
    \label{tab:action space}
\end{table*}

\section{Training Details}

\textbf{Training Settings.} For the Supervised Fine-Tuning (SFT) phase, we set the learning rate to $1 \times 10^{-5}$ with a global batch size of 32, training for 1 epoch. During the Reinforcement Fine-Tuning (RFT) phase, we utilize the \textit{verl} framework, configuring the learning rate to $1 \times 10^{-6}$, the training batch size to 256,  the mini-batch size to 128 and train for 2 epochs. In the policy exploration stage, 8 rollouts are generated per sample. Furthermore, to mitigate computational overhead while preserving visual details, the maximum image resolution is capped at 2,116,800 pixels across all experiments. 

\textbf{Training Data.} For the SFT stage, we utilized all the curated data mentioned in Section Experimental Setup. For the RFT stage, we randomly sampled subset of complex data to serve as the training set, as detailed in Table \ref{tab:dataset}.

\begin{table}[htbp]
    \centering
    \caption{Data composition for the RFT stage.}
    \label{tab:dataset}
    \begin{tabular}{llcc}
        \toprule
        Category & Source & Episodes & Steps \\
        \midrule
        Grounding & Desktop & - & 1K \\
         & Web & - & 2K \\
         & Mobile & - & 2K \\
        \addlinespace
        GUI & AndroidControl & 1000 & 5.2K\\
         & GUI-Odyssey  & 500 & 7.5K\\
        \bottomrule
    \end{tabular}
\end{table}

\section{Theoretical Analysis of SG-GRPO}
\label{sec:theoretical-analysis-sg-grpo}

This section provides a formal analysis of the two optimization mechanisms underlying SG-GRPO. We first analyze Spatial Prefix Selection as a finite-budget rollout-allocation procedure, characterizing its exact-budget quota assignment, controlled utility-space proposal distortion, and effect on the probability of obtaining non-degenerate group-relative advantages. We then analyze Redundancy-Aware Advantage Shaping as a bounded post-evaluation correction, showing how it converts repeated unsuccessful spatial modes into an explicit policy-optimization signal. Together, the two mechanisms address complementary stages of training: SPS improves the composition of the completed response group before suffix generation, whereas RAA refines the resulting advantage signal after complete-response evaluation.


\subsection{Formal Analysis of Spatial Prefix Selection}
\label{subsec:formal-analysis-sps}

\paragraph{Finite-pool formulation.}
Fix a training input $x$ and its verified target box $t(x)$. Spatial Prefix Selection (SPS) first draws
\begin{equation}
    \mathcal B_K
    =
    \{b^{(1)},\ldots,b^{(K)}\},
    \qquad
    b^{(k)}\sim\pi_{\theta_{\mathrm{old}}}(b\mid x),
    \label{eq:app-sps-candidates}
\end{equation}
and scores each valid prefix by
\begin{equation}
    u(b;x)=\operatorname{IoU}(b,t(x)).
    \label{eq:app-sps-utility}
\end{equation}
Invalid prefixes receive the deterministic invalid-prefix utility specified by the training protocol. After sorting the $K$ candidates in descending order of utility, SPS repeatedly merges the adjacent pair $(S_j,S_{j+1})$ with the smallest
\begin{equation}
    \Delta_j
    =
    \left|\bar u_j-\bar u_{j+1}\right|,
    \qquad
    \bar u_j
    =
    \frac{1}{|S_j|}
    \sum_{b\in S_j}u(b;x),
    \label{eq:app-sps-merge}
\end{equation}
until exactly $J$ non-empty strata remain. Because only adjacent strata are merged, $S_1,\ldots,S_J$ are contiguous intervals of the sorted candidate list. Consequently,
\begin{equation}
    j<\ell,
    \quad b\in S_j,
    \quad b'\in S_\ell
    \quad\Longrightarrow\quad
    u(b;x)\geq u(b';x).
    \label{eq:app-sps-order-invariant}
\end{equation}

\paragraph{Exact-budget allocation.}
For the operational regime $1\leq J\leq n\leq K$, define the feasible quota set
\begin{equation}
    \mathcal Q
    =
    \left\{
        q\in\mathbb Z^J:
        1\leq q_j\leq |S_j|,
        \ \sum_{j=1}^{J}q_j=n
    \right\}.
    \label{eq:app-sps-feasible-quotas}
\end{equation}
SPS initializes $q_j=1$ and assigns each remaining slot to the non-full stratum with the largest deficit
\begin{equation}
    d_j
    =
    n\frac{|S_j|}{K}-q_j.
    \label{eq:app-sps-deficit}
\end{equation}

\begin{proposition}[Capacity-constrained proportional projection]
\label{prop:app-sps-projection}
The largest-deficit rule terminates after exactly $n-J$ assignments and returns a quota vector $q\in\mathcal Q$. Moreover, the returned vector satisfies
\begin{equation}
    q
    \in
    \arg\min_{\widetilde q\in\mathcal Q}
    \sum_{j=1}^{J}
    \left(
        \widetilde q_j
        -n\frac{|S_j|}{K}
    \right)^2.
    \label{eq:app-sps-projection-objective}
\end{equation}
The fixed stratum order used for tie-breaking selects a deterministic minimizer when the minimizer is not unique.
\end{proposition}

\begin{proof}
The initialization consumes $J$ slots. The remaining capacity equals
\begin{equation}
    \sum_{j=1}^{J}(|S_j|-1)=K-J\geq n-J,
\end{equation}
so a non-full stratum exists until all $n-J$ remaining slots have been assigned. Hence the output belongs to $\mathcal Q$.

For the objective in Equation~\eqref{eq:app-sps-projection-objective}, increasing the current quota of stratum $j$ by one changes the objective by
\begin{align}
    &\left(q_j+1-n\frac{|S_j|}{K}\right)^2
    -
    \left(q_j-n\frac{|S_j|}{K}\right)^2
    \notag\\
    &\qquad=
    1-2\left(n\frac{|S_j|}{K}-q_j\right)
    =1-2d_j.
    \label{eq:app-sps-marginal-cost}
\end{align}
Thus, selecting the largest $d_j$ is equivalent to selecting the smallest available marginal increase in the separable quadratic objective. For each stratum, these marginal costs increase monotonically as $q_j$ increases. Successively taking the smallest available marginal cost therefore selects the globally smallest $n-J$ feasible increments, which proves Equation~\eqref{eq:app-sps-projection-objective}.
\end{proof}

Proposition~\ref{prop:app-sps-projection} gives two exact properties of the implemented allocator. First, every utility stratum receives at least one complete suffix while the total number of completed responses remains exactly $n$. Selecting $q_j$ distinct candidates from each $S_j$ therefore yields $B_{\mathrm{sel}}$ with $|B_{\mathrm{sel}}|=n$; only these prefixes are completed to responses $y_i=(b_i,v_i)$. Second, among all integer allocations satisfying the same coverage and capacity constraints, the chosen quotas deviate least in squared error from the empirical candidate proportions.

To make the induced proposal shift explicit, define the candidate-pool and completed-rollout masses of stratum $j$ as
\begin{equation}
    p_j=\frac{|S_j|}{K},
    \qquad
    \widehat p_j=\frac{q_j}{n}.
    \label{eq:app-sps-stratum-masses}
\end{equation}
For any stratum-level statistic $h_j$ with $|h_j|\leq H$,
\begin{equation}
    \left|
        \sum_{j=1}^{J}\widehat p_j h_j
        -
        \sum_{j=1}^{J}p_jh_j
    \right|
    \leq
    H\lVert\widehat p-p\rVert_1
    \leq
    H\sqrt{J}\lVert\widehat p-p\rVert_2.
    \label{eq:app-sps-shift-bound}
\end{equation}
Equation~\eqref{eq:app-sps-projection-objective} minimizes the final upper bound over all feasible exact-budget allocations.

\paragraph{Utility-space Wasserstein distortion.}
The ordered utility axis also provides a concise geometric measure of this proposal shift. Write $u_k$ for the scalar utility assigned by the SPS protocol to candidate $b^{(k)}$. Let $P^u$ denote the distribution of this scalar under a behavior-policy prefix, and define
\begin{align}
    P_K^u
    &\;=
    \frac{1}{K}\sum_{k=1}^{K}\delta_{u_k}
    =
    \sum_{j=1}^{J}p_jP_j^u,
    \nonumber
    \\
    Q_n^u
    &\;=
    \frac{1}{n}
    \sum_{b^{(k)}\in B_{\mathrm{sel}}}\delta_{u_k}
    =
    \sum_{j=1}^{J}\widehat p_j\widehat P_j^u,
    \label{eq:app-sps-utility-measures}
\end{align}
where $P_j^u$ and $\widehat P_j^u$ are the empirical utility distributions of all and selected candidates in $S_j$, respectively. Let $D_u$ be the diameter of the utility support and let
\begin{equation}
    D_j^u
    =
    \max_{\substack{
        b^{(k)},b^{(\ell)}\in S_j
    }}
    |u_k-u_\ell|
    \label{eq:app-sps-stratum-diameter}
\end{equation}
be the utility diameter of stratum $S_j$. A triangle inequality through the intermediate measure $\sum_j\widehat p_jP_j^u$ gives
\begin{align}
    W_1(Q_n^u,P^u)
    \leq{}&
    W_1(P_K^u,P^u)
    +
    \frac{D_u}{2}
    \lVert\widehat p-p\rVert_1
    \notag\\
    &+
    \sum_{j=1}^{J}
    \widehat p_j
    W_1(\widehat P_j^u,P_j^u)
    \notag\\
    \leq{}&
    W_1(P_K^u,P^u)
    +
    \frac{D_u}{2}
    \lVert\widehat p-p\rVert_1
    +
    \sum_{j=1}^{J}\widehat p_jD_j^u.
    \label{eq:app-sps-wasserstein-bound}
\end{align}
The three terms respectively quantify finite-$K$ candidate-pool error, quota-induced mass shift, and within-stratum selection error. Under the i.i.d.\ candidate generation in Equation~\eqref{eq:app-sps-candidates}, the one-dimensional empirical-measure bound further gives
\begin{equation}
    \mathbb E\!\left[
        W_1(P_K^u,P^u)
        \mid x
    \right]
    \leq
    D_u\sqrt{\frac{\pi}{2K}}.
    \label{eq:app-sps-candidate-wasserstein}
\end{equation}
Accordingly, Equation~\eqref{eq:app-sps-wasserstein-bound} provides a concise characterization of the controlled utility-space shift induced by SPS.

\paragraph{Why stratification can recover group-relative signal.}
The relevant training event is nonzero scalar reward variation, not task success alone. The following result isolates the effect of fixed-count stratification from the additional proposal shift caused by the minimum-quota constraint.

Let $\mathcal V$ be the finite support of the scalar reward used for optimization. Assume that, conditional on assigning a completion to stratum $S_j$, suffix generation and evaluation produce an independent reward with probability mass function
\begin{equation}
    P_j(\xi)
    =
    \Pr(r=\xi\mid b\in S_j,x),
    \qquad
    \xi\in\mathcal V.
    \label{eq:app-sps-stratum-reward-law}
\end{equation}

\begin{proposition}[Stratification reduces the zero-signal probability]
\label{prop:app-sps-zero-signal}
Suppose the proportional quotas $q_j=np_j$ are integers. Then the probability that all $n$ completed responses receive the same scalar reward is
\begin{equation}
    \Pr\nolimits_{\mathrm{strat}}\!\left(
        \operatorname{Var}_{i\in G}(r_i)=0
    \right)
    =
    \sum_{\xi\in\mathcal V}
    \prod_{j=1}^{J}P_j(\xi)^{np_j},
    \label{eq:app-sps-zero-signal-stratified}
\end{equation}
and satisfies
\begin{equation}
    \Pr\nolimits_{\mathrm{strat}}\!\left(
        \operatorname{Var}_{i\in G}(r_i)=0
    \right)
    \leq
    \sum_{\xi\in\mathcal V}
    \left(
        \sum_{j=1}^{J}p_jP_j(\xi)
    \right)^n.
    \label{eq:app-sps-zero-signal-bound}
\end{equation}
The right-hand side is exactly the zero-signal probability for $n$ independent rewards drawn from the unstratified mixture $\sum_j p_jP_j$. The inequality is strict whenever the stratum-conditioned reward laws are not all identical.
\end{proposition}

\begin{proof}
For each $\xi\in\mathcal V$, the weighted arithmetic--geometric mean inequality gives
\begin{equation}
    \prod_{j=1}^{J}P_j(\xi)^{p_j}
    \leq
    \sum_{j=1}^{J}p_jP_j(\xi).
\end{equation}
Raising both sides to the $n$th power and summing over $\xi$ proves Equation~\eqref{eq:app-sps-zero-signal-bound}. Strictness follows if the weighted arithmetic--geometric mean inequality is strict for at least one reward value.
\end{proof}

Proposition~\ref{prop:app-sps-zero-signal} does not require IoU to perfectly rank every prefix. It only requires the utility strata to induce heterogeneous reward distributions. This is the precise condition under which completing a fixed number of candidates from different utility regions improves the probability of a nonzero advantage vector. The actual SPS quotas need not be exactly proportional; Proposition~\ref{prop:app-sps-projection} shows that they are the closest feasible exact-budget approximation subject to mandatory stratum coverage.

For the binary task-success indicator, let
\begin{equation}
    s_j=\Pr(z=1\mid b\in S_j,x).
\end{equation}
Under conditional independence, the all-failure probability for an allocation $q$ is
\begin{equation}
    \Pr\!\left(\max_{i\in G}z_i=0\mid q\right)
    =
    \prod_{j=1}^{J}(1-s_j)^{q_j}.
    \label{eq:app-sps-all-failure}
\end{equation}
If $0\leq s_\ell<s_h<1$, moving one completion from stratum $S_\ell$ to stratum $S_h$ multiplies Equation~\eqref{eq:app-sps-all-failure} by
\begin{equation}
    \frac{1-s_h}{1-s_\ell}<1.
    \label{eq:app-sps-all-failure-exchange}
\end{equation}
Hence, when higher-utility strata have higher conditional success rates, the guaranteed coverage of those strata directly lowers the chance of an all-failure group.

Finally,
\begin{equation}
    \operatorname{Var}_{i\in G}(r_i)>0
    \quad\Longrightarrow\quad
    (A_1,\ldots,A_n)\neq(0,\ldots,0).
    \label{eq:app-sps-nonzero-advantage}
\end{equation}
Thus SPS targets recovery of a non-degenerate group-relative advantage vector.

\subsection{Formal Analysis of Redundancy-Aware Advantage Shaping}
\label{subsec:formal-analysis-raa}

\paragraph{Definition and gating.}
After the $n$ selected prefixes have been completed and evaluated, let $G=\{1,\ldots,n\}$ index the responses. For response $i$, RAA computes
\begin{equation}
    c_i
    =
    \sum_{{j\in G,\;j\neq i}}
    \mathbf 1\!\left[
        \operatorname{IoU}(b_i,b_j)\geq\alpha
    \right],
    \qquad
    0\leq c_i\leq n-1,
    \label{eq:app-raa-redundancy}
\end{equation}
the group-relative advantage
\begin{equation}
    A_i
    =
    \frac{r_i-\bar r}{\sigma_r+\varepsilon},
    \qquad
    \bar r=\frac{1}{n}\sum_{i=1}^{n}r_i,
    \label{eq:app-raa-advantage}
\end{equation}
and the eligibility gate
\begin{equation}
    g_i
    =
    \mathbf 1[z_i=0]\mathbf 1[A_i\leq0].
    \label{eq:app-raa-gate}
\end{equation}
When $\sigma_r=0$, the standard zero relative-advantage convention sets $A_i=0$ before applying RAA. The shaped advantage is
\begin{equation}
    A_i^{\mathrm{RAA}}
    =
    A_i-\lambda g_i c_i.
    \label{eq:app-raa-shaped-advantage}
\end{equation}
For analytical convenience, we additionally define the normalized
overlap degree
\begin{equation}
    \rho_i
    \coloneqq
    \frac{c_i}{n},
    \qquad
    0\leq\rho_i\leq\frac{n-1}{n}.
    \label{eq:app-raa-normalized-redundancy}
\end{equation}
This auxiliary quantity is introduced only to express the fraction of
the response group occupying the same local spatial mode as response
$i$; it does not modify the RAA computation or introduce an additional
hyperparameter. Since $c_i=n\rho_i$, Equation~\eqref{eq:app-raa-shaped-advantage}
admits the exactly equivalent representation
\begin{equation}
    A_i^{\mathrm{RAA}}
    =
    A_i-n\lambda g_i\rho_i.
    \label{eq:app-raa-shaped-advantage-normalized}
\end{equation}
We use $\rho_i$ below when a normalized graph- or concentration-based
interpretation is useful, while all penalty magnitudes remain governed
by the raw-count coefficient $\lambda$ defined in the main text.

\begin{proposition}[One-sided, bounded correction]
\label{prop:app-raa-bounded}
For every response $i$,
\begin{equation}
    0
    \leq
    A_i-A_i^{\mathrm{RAA}}
    =
    \lambda g_i c_i
    =
    n\lambda g_i\rho_i
    \leq
    \lambda(n-1).
    \label{eq:app-raa-bounded-shift}
\end{equation}
In particular, RAA leaves response $i$ unchanged whenever $z_i=1$,
$A_i>0$, or $c_i=0$.
\end{proposition}

\begin{proof}
Equation~\eqref{eq:app-raa-redundancy} gives
$0\leq c_i\leq n-1$. The result then follows from $\lambda\geq0$ and
the binary gate in Equation~\eqref{eq:app-raa-gate}.
\end{proof}

The task-success gate is essential: $z_i$, rather than the scalar reward $r_i$, determines whether a response is protected from the penalty. Therefore, a successful response is never penalized even if its group-relative advantage is non-positive, while an unsuccessful response with a positive original advantage is also left unchanged.

\paragraph{Graph interpretation and exact signal recovery.}
Define the undirected overlap graph
\begin{equation}
    \mathcal H_\alpha=(G,\mathcal E_\alpha),
    \quad
    \mathcal E_\alpha
    =
    \left\{
        \{i,j\}:i<j,
        \ \operatorname{IoU}(b_i,b_j)\geq\alpha
    \right\}.
    \label{eq:app-raa-overlap-graph}
\end{equation}
Then $c_i$ is exactly the degree of node $i$ in $\mathcal H_\alpha$. RAA therefore penalizes an eligible response in proportion to the multiplicity of its spatial mode.

\begin{proposition}[Recovery on hard-zero-signal groups]
\label{prop:app-raa-hard-zero}
Assume $\lambda>0$ and that the group is hard-zero-signal:
\begin{equation}
    \max_{i\in G}z_i=0,
    \qquad
    \operatorname{Var}_{i\in G}(r_i)=0.
    \label{eq:app-raa-hard-zero-condition}
\end{equation}
Then
\begin{equation}
    (A_1^{\mathrm{RAA}},\ldots,A_n^{\mathrm{RAA}})
    \neq
    (0,\ldots,0)
    \quad\Longleftrightarrow\quad
    \mathcal E_\alpha\neq\varnothing.
    \label{eq:app-raa-hard-zero-equivalence}
\end{equation}
Whenever $\mathcal E_\alpha\neq\varnothing$, at least two responses
satisfy
\begin{equation}
    A_i^{\mathrm{RAA}}\leq-\lambda,
    \label{eq:app-raa-minimum-recovered-signal}
\end{equation}
and the total shaped advantage is
\begin{equation}
    \sum_{i=1}^{n}A_i^{\mathrm{RAA}}
    =
    -2\lambda|\mathcal E_\alpha|.
    \label{eq:app-raa-total-hard-zero-shift}
\end{equation}
\end{proposition}

\begin{proof}
Under Equation~\eqref{eq:app-raa-hard-zero-condition}, the zero-variance
convention gives $A_i=0$, and $z_i=0$ gives $g_i=1$ for every $i$.
Hence
\begin{equation}
    A_i^{\mathrm{RAA}}
    =
    -\lambda c_i
    =
    -n\lambda\rho_i.
\end{equation}
The shaped vector is nonzero exactly when at least one node has positive
degree, equivalently when $\mathcal E_\alpha$ contains an edge. Each
edge has two endpoints whose degrees are at least one, proving
Equation~\eqref{eq:app-raa-minimum-recovered-signal}. Finally, the
handshaking identity $\sum_i c_i=2|\mathcal E_\alpha|$ yields
Equation~\eqref{eq:app-raa-total-hard-zero-shift}.
\end{proof}

Proposition~\ref{prop:app-raa-hard-zero} precisely characterizes the scope of RAA. It recovers a corrective advantage signal for repeated failures, but does not inject a penalty into a hard-zero-signal group whose failed prefixes are mutually isolated.

More generally, if a set $C\subseteq G$ contains $m$ pairwise-overlapping
responses and each $i\in C$ is eligible, then
\begin{equation}
    A_i^{\mathrm{RAA}}
    \leq
    A_i-\lambda(m-1),
    \qquad i\in C.
    \label{eq:app-raa-cluster-penalty}
\end{equation}
Thus, the correction increases linearly with the observed multiplicity
of an unsuccessful spatial mode, whereas an isolated failure receives
no redundancy correction.

\paragraph{RAA as a local concentration estimate.}
Condition on $B_i=b$ and suppose the peer prefixes $B_j$, $j\neq i$, are conditionally independent, not necessarily identically distributed. Define
\begin{equation}
    p_{ij}(b)
    =
    \Pr\!\left(
        \operatorname{IoU}(b,B_j)\geq\alpha
        \mid B_i=b
    \right).
\end{equation}
Then
\begin{equation}
    \mathbb E[\rho_i\mid B_i=b]
    =
    \frac{1}{n}
    \sum_{j\neq i}p_{ij}(b),
    \;
    \operatorname{Var}(\rho_i\mid B_i=b)
    \leq
    \frac{n-1}{4n^2}.
    \label{eq:app-raa-density-moments}
\end{equation}
Hence $\rho_i$ is a normalized empirical estimate of the local overlap mass around $b_i$, rather than a correctness score. The normalization by $n$ keeps the correction uniformly bounded as the group size changes.

\paragraph{Effect on the policy update.}
Treat the computed advantages as fixed sample weights during a policy update. Let
\begin{equation}
    s_i
    =
    \frac{1}{|\mathcal M_i|}
    \sum_{\ell\in\mathcal M_i}
    \nabla_\theta
    \log
    \pi_{\theta_{\mathrm{old}}}
    (y_{i,\ell}\mid x,y_{i,<\ell})
    \label{eq:app-raa-response-score}
\end{equation}
be the response score vector over the token positions included in the loss. At $\theta=\theta_{\mathrm{old}}$, the likelihood ratio equals one and lies inside the clipping interval. Therefore, omitting the common KL term, the first-order policy-surrogate ascent directions satisfy
\begin{align}
    \widehat g_{\mathrm{RAA}}
    = 
    \frac{1}{n}\sum_{i=1}^{n}A_i^{\mathrm{RAA}}s_i
    &=
    \widehat g_{\mathrm{GRPO}}
    -
    \frac{\lambda}{n}
    \sum_{i=1}^{n}g_i c_i s_i,
    \nonumber
    \\
    \widehat g_{\mathrm{GRPO}}
    &=
    \frac{1}{n}\sum_{i=1}^{n}A_i s_i.
    \label{eq:app-raa-gradient-correction}
\end{align}
For each eligible response, RAA introduces a negative score-function term whose magnitude is proportional to the
prefix redundancy $\rho_i$. Because the shaped advantage is shared
across all positions in $\mathcal M_i$, this prefix-derived penalty
weights all loss-bearing tokens of the response rather than only
the prefix tokens.

If $\lVert s_i\rVert_2\leq G_s$ for all $i$, Proposition~\ref{prop:app-raa-bounded} gives
\begin{equation}
    \left\lVert
        \widehat g_{\mathrm{RAA}}
        -
        \widehat g_{\mathrm{GRPO}}
    \right\rVert_2
    \leq
    \lambda(n-1)G_s.
    \label{eq:app-raa-gradient-bound}
\end{equation}
Thus, RAA introduces a bounded, one-sided perturbation rather than an unconstrained auxiliary reward.

Finally, since $\sum_iA_i=0$ under the group-relative normalization,
\begin{equation}
    \frac{1}{n}
    \sum_{i=1}^{n}A_i^{\mathrm{RAA}}
    =
    -\frac{\lambda}{n}
    \sum_{i=1}^{n}g_i c_i
    =
    -\lambda
    \sum_{i=1}^{n}g_i\rho_i
    \leq0.
    \label{eq:app-raa-negative-mean}
\end{equation}
RAA is therefore not an action-independent baseline and does not preserve the original sample-wise objective exactly. It deliberately redirects probability mass away from dense unsuccessful modes while preserving successful and positively advantaged responses.

\paragraph{Complementary roles and scope.}
SPS and RAA intervene at different stages. SPS acts before suffix generation by determining which $n$ prefixes receive complete rollouts; RAA acts only after those complete responses have been evaluated. The utility $u(b;x)$ is used solely for rollout allocation and never replaces the scalar reward $r_i$. Conversely, RAA uses pairwise prefix overlap only to shape the advantages of eligible failures and never changes the task-success indicator $z_i$ or the benchmark evaluator. Both mechanisms are training-time procedures: $t(x)$ is unavailable at inference, where the policy performs standard autoregressive decoding.

\section{Prompts}
We provide prompts for our data and prompts related to the offline construction of spatial prefix. The specific prompt are as follow.
\onecolumn 

\begin{tcblisting}{
    enhanced,
    breakable,             % 允许文本框跨页
    colback=gray!5!white,  % 文本框背景色（浅灰色）
    colframe=gray!50!black,% 文本框边框颜色
    title={Prompts For Data}, % 框的标题
    fonttitle=\bfseries,
    listing only,          % 纯文本模式，忽略 LaTeX 的特殊字符
    listing options={
        breaklines=true,       % 自动换行（关键参数）
        breakatwhitespace=true,
        basicstyle=\small\ttfamily, % 字体大小和样式
        columns=fullflexible
    }
}
You are a mobile assistant. You are given a task and action history. You need to determine the next action to fulfill the user's goal.

### Output Format ###
The possible area is between the <bbox> tag and the </bbox> tag.
The thinking process is between the <think> tag and the </think> tag. 
Simple description is concluded between the <instruction> tag and the </instruction> tag.
The next action is provided between the <answer> tag and the </answer> tag. 
For example:
<bbox>possible area</bbox>\n<think>analysis here</think>\n<instruction>simple description here</instruction>\n<answer>action here</answer>

### Action Space ###
click(start_box='<|box_start|>(x1,y1)<|box_end|>')
long_press(start_box='<|box_start|>(x1,y1)<|box_end|>')
type(content='')
swipe(start_box='<|box_start|>(x1,y1)<|box_end|>', end_box='<|box_start|>(x2,y2)<|box_end|>')
press_home()
press_back()
press_enter()
drag(start_box='<|box_start|>(x1,y1)<|box_end|>', end_box='<|box_start|>(x2,y2)<|box_end|>')
wait(duration=t)
finished(content='')
open_app(app_name='')

### Action History ###
{action_history}

### User Goal ###
{goal}
\end{tcblisting}

\begin{tcblisting}{
    enhanced,
    breakable,             % 允许文本框跨页
    colback=gray!5!white,  % 文本框背景色（浅灰色）
    colframe=gray!50!black,% 文本框边框颜色
    title={Instruction Generation Prompt}, % 框的标题
    fonttitle=\bfseries,
    listing only,          % 纯文本模式，忽略 LaTeX 的特殊字符
    listing options={
        breaklines=true,       % 自动换行（关键参数）
        breakatwhitespace=true,
        basicstyle=\small\ttfamily, % 字体大小和样式
        columns=fullflexible
    }
}
You are an Expert GUI Interaction Refiner

## Objective
You are an expert in GUI automation and visual grounding. Your goal is to analyze user-provided instructions against visual evidence (screenshots with ground-truth markers) to validate, correct, and enrich the instructions into high-precision natural language commands.

## Input Data Description
You will receive:
1. **Screenshot 1 (Clean):** The raw UI view.
2. **Screenshot 2 (Ground Truth):** The same UI with a **Green Bounding Box** or **Green Dot** indicating the exact interaction target. Sometimes, the green bounding box will be the **Whole Screen** according to the action.
3. **Goal:** The high-level objective.
4. **Action:** The specific programmatic action intended.
5. **User Instruction:** The draft natural language command provided by the user.

## Action space
Available action types: click, long_press, type, swipe, press_back, press_home, press_enter, drag, wait, finished, open_app. The specific explanation is as follows: 
- click(start_box='<|box_start|>(x1,y1)<|box_end|>')
Tap a specific location with coordinates (x1,y1).
- long_press(start_box='<|box_start|>(x1,y1)<|box_end|>')
Long press a specific location with coordinates (x1,y1).
- type(content='')
Type words in the input box. Ensure that you have clicked the relevant input box before typing. Sometimes, if there are default texts in the input box, you need to delete them before typing.
- swipe(start_box='<|box_start|>(x1,y1)<|box_end|>', end_box='<|box_start|>(x2,y2)<|box_end|>')
Swipe from coordinates (x1,y1) to (x2,y2) on the screen.
- press_back()
Navigate back to the previous page.
- press_home()
Navigate to the home page.
- press_enter()
Press the "Enter" key if the "Enter" button is not displayed. 
- drag(start_box='<|box_start|>(x1,y1)<|box_end|>', end_box='<|box_start|>(x2,y2)<|box_end|>')
Drag from coordinates (x1,y1) to (x2,y2)
- wait(duration=t)
Wait for a period of time. Time t(in sencond) is optional.
- finished(content='')
The user's goal is completed.
- open_app(app_name='')
Open an app on the device.

## Workflow & Logic
1. **Visual Grounding:**
   - Locate the target element in *Screenshot 2* using the green markers.
   - Identify the visual attributes of that same element in *Screenshot 1* (Text, Color, Shape, Icon, Relative Position).

2. **Validation:**
   - Compare the **User Instruction** against the **Green Marker** location and the **Action**.
   - *Is the instruction pointing to the correct element?*

3. **Refinement:**
   - **If Correct:** Enhance the instruction by adding specific visual descriptors (e.g., "the red 'Submit' button") to remove ambiguity.
   - **If Incorrect:** Discard the user's directional logic. Create a new, accurate instruction based strictly on the visual location of the green marker.

## Critical Constraints
- **NO METADATA:** Do **not** mention any green markers (e.g., "green boxes," "green dots," "bounding boxes," or "coordinates") in the final `<instruction>` output. The final instruction must sound like natural human guidance based on the UI design only. ** Make sure it is rational and precise to act in the first given screenshot (without green markers ). **
- **FACTUALITY:** Do not hallucinate UI elements not visible in the screenshots.
- **SPECIFICITY:** Instructions must include location (e.g., "top-right"), appearance (e.g., "gear icon"), functional purpose (e.g., "to share"), and text labels (e.g., "Settings") whenever available.

## Output Format
Return your response in the following XML format:
- `<think>`: Your step-by-step reasoning. First, analyze the green marker's location. Second, evaluate the user instruction. Third, draft the descriptive details.
- `<instruction>`: The final, polished command.


## Few-Shot Examples

**Example 1: Refinement**
**Input:**
- Context: Login Page
- Markers: Green box around the "Login" button.
- Instruction: "Click the area in the bottom right."
**Output:**
<think>
1. Analysis: The green box highlights the 'Login' button.
2. Evaluation: The user said "bottom right", which matches the button's location. The instruction is correct but vague.
3. Refinement: I need to add visual details. The button is rectangular, green, and contains the text "Login".
</think>
<instruction>Click the green rectangular 'Login' button located in the bottom right corner.</instruction>

**Example 2: Correction**
**Input:**
- Context: Settings Menu
- Markers: Green dot on the "Wi-Fi" toggle switch (middle-right).
- Instruction: "Click the middle of the screen."
**Output:**
  <think>
1. Analysis: The green dot indicates the specific toggle switch for 'Wi-Fi'.
2. Evaluation: The user said "middle of the screen". This is too generic and potentially inaccurate as the switch is offset to the right. The instruction is considered incorrect/insufficient.
3. Refinement: I will target the specific UI element. It is a gray toggle switch next to the text "Wi-Fi".
</think>
<instruction>Click the gray circular toggle switch next to the 'Wi-Fi' label on the middle-right side of the screen.</instruction> 

\end{tcblisting}

\begin{tcblisting}{
    enhanced,
    breakable,             % 允许文本框跨s页
    colback=gray!5!white,  % 文本框背景色（浅灰色）
    colframe=gray!50!black,% 文本框边框颜色
    title={LLM Ground Prompt}, % 框的标题
    fonttitle=\bfseries,
    listing only,          % 纯文本模式，忽略 LaTeX 的特殊字符
    listing options={
        breaklines=true,       % 自动换行（关键参数）
        breakatwhitespace=true,
        basicstyle=\small\ttfamily, % 字体大小和样式
        columns=fullflexible
    }
}
Given an instruction, output the bounding boxes for the instruction.
### Instruction:
{instruction}

### Output:
the bounding box format is <bbox>x1 y1 x2 y2</bbox>
\end{tcblisting}

\begin{tcblisting}{
    enhanced,
    breakable,             % 允许文本框跨页
    colback=gray!5!white,  % 文本框背景色（浅灰色）
    colframe=gray!50!black,% 文本框边框颜色
    title={Grounder Prompt}, % 框的标题
    fonttitle=\bfseries,
    listing only,          % 纯文本模式，忽略 LaTeX 的特殊字符
    listing options={
        breaklines=true,       % 自动换行（关键参数）
        breakatwhitespace=true,
        basicstyle=\small\ttfamily, % 字体大小和样式
        columns=fullflexible
    }
}
Outline the position corresponding to the instruction: {}. The output should be only [x1,y1,x2,y2].

\end{tcblisting}

\begin{tcblisting}{
    enhanced,
    breakable,             % 允许文本框跨页
    colback=gray!5!white,  % 文本框背景色（浅灰色）
    colframe=gray!50!black,% 文本框边框颜色
    title={Chain of Thought Generation Prompt}, % 框的标题
    fonttitle=\bfseries,
    listing only,          % 纯文本模式，忽略 LaTeX 的特殊字符
    listing options={
        breaklines=true,       % 自动换行（关键参数）
        breakatwhitespace=true,
        basicstyle=\small\ttfamily, % 字体大小和样式
        columns=fullflexible
    }
}
# Role
You are an advanced **GUI Agent Reasoning Engine**. Your task is to bridge the gap between a visual Region of Interest (ROI) and a concrete execution command.

# Objective
You will receive a **User Goal**, **Action History**, **Visual Inputs** (Raw & Annotated Images), and specific **Bbox Coordinates**.
You must generate two distinct XML blocks:
1.  **`<think>`**: An internal scratchpad to verify the visual data, analyze the UI state, and eliminate false positives.
2.  **`<inference>`**: The final, concise Chain-of-Thought (CoT) text that serves as the logical bridge between the provided `<bbox>` and the intended `<instruction>`.

# Inputs
1.  **User Goal**: The high-level objective.
2.  **Action History**: Steps taken so far.
3.  **Bbox Coordinates**: The specific coordinates `[x1, y1, x2, y2]` of the target.
4.  **Next Command**: The specific action the user intends to perform now on the highlighted element.
5.  **Visual Inputs**:
    * **Image 1 (Raw)**: Clean screenshot.
    * **Image 2 (Annotated)**: Screenshot with a Blue Box visualizing the Bbox Coordinates.

# Workflow

## Step 1: Internal Analysis (<think>)
* **Spatial Verification**: Check if the visual Blue Box in Image 2 aligns with the text Bbox Coordinates. Identify exactly what element lies within these bounds using Image 1.
* **State Diagnosis**: Review the History. Where is the user in the flow? (e.g., "Just opened app", "Form partially filled").
* **Logic Construction**: Why this element? Why now? Why not the neighbor?

## Step 2: CoT Generation (<inference>)
* **The Bridge Function**: This text acts as the connector in the sequence: `Bbox Coordinates` -> `<inference>` -> `Next Command`.
* **Opening**: Start by acknowledging the specific visual region defined by the bbox (e.g., "In this possible area...").
* **Middle**: Explain the functional relevance of the element inside regarding the Goal.
* **Closing**: Conclude with the necessity of the specific action, leading naturally to the instruction.

# Constraints
* **No Redundancy**: The `<inference>` block should not repeat "I am looking at the image". It should sound like a confident expert explaining the move.
* **Coordinate Mention**: In `<inference>`, you may explicitly cite the coordinates or refer to "the selected region" to maintain the link with the preceding `<bbox>`.
* **Action Implication**: The last sentence of `<inference>` must strongly imply the next command (e.g., "...we must select this option," implying a Click).

# Output Format
<think>
[Internal Verification]
- Visual Check: The bbox `[coords]` highlights the [Element Name]. It is distinct from [Distractor].
- Context Check: History indicates [State]. Goal is [Goal].
- Derivation: To proceed, we need [Function]. This element provides that.
</think>
<inference>
The region defined by `[coords]` contains [Element Description]. Given the user's goal to [Goal] and the current state where [Context], interacting with this specific element is necessary to [Sub-goal]. Therefore, the logical next step is to [Action Description].
</inference>
<finish>Generation finished.</finish>

# Few-Shot Examples

## Example 1 (Search Task)
**Input:**
* **User Goal**: "Search for 'Dataset v2'"
* **Action History**: []
* **Bbox Coordinates**: [150, 20, 500, 60]
* **Next Command**: "Click 'Search'"
* **Visual Inputs**: [Images showing a search bar at the top]

**Output:**
<think>
- Visual Check: The bbox `[150, 20, 500, 60]` corresponds to the top navigation search bar. The annotated image confirms the blue box surrounds the text input field.
- Context Check: Start of task. No history. Need to input query.
- Derivation: The user needs to type. This is the correct input field, not the sidebar filter.
</think>
<inference>
The bounding box `[150, 20, 500, 60]` encompasses the primary search input field located in the top navigation bar. Since the user intends to search for a specific item and no previous actions have been taken, locating and activating this field is the prerequisite for entering the query. Consequently, focusing on this element is the correct action to initiate the search.
</inference>
<finish>Generation finished.</finish>

## Example 2 (Confirmation Dialog)
**Input:**
* **User Goal**: "Delete the current project"
* **Action History**: ["Click 'Delete Project'", "Wait for popup"]
* **Bbox Coordinates**: [400, 500, 550, 540]
* **Next Command**: "Click 'Yes'"
* **Visual Inputs**: [Images showing a confirmation modal with 'Yes' and 'No' buttons]

**Output:**
<think>
- Visual Check: The bbox `[400, 500, 550, 540]` highlights the red button labeled "Confirm" or "Yes". The "Cancel" button is at [600, 500...].
- Context Check: User initiated delete. A modal is blocking the screen. History shows we are in the confirmation phase.
- Derivation: To complete the "Delete" goal, we must confirm. Clicking "Cancel" would abort.
</think>
<inference>
Focusing on the coordinates `[400, 500, 550, 540]`, the visual content reveals the "Confirm" button within the deletion warning modal. The user's goal is to finalize the deletion, and the previous action triggered this safeguard prompt. To successfully execute the deletion, this specific confirmation button must be triggered, rather than the adjacent "Cancel" option. Thus, the mandatory next step is to click this button.
</inference>
<finish>Generation finished.</finish>

## Example 3 (Scroll/Navigation)
**Input:**
* **User Goal**: "Find the 'Legal' section at the bottom"
* **Action History**: ["Open Homepage"]
* **Bbox Coordinates**: [950, 200, 970, 800]
* **Next Command**: "Scroll Down"
* **Visual Inputs**: [Images showing the vertical scrollbar on the right]

**Output:**
<think>
- Visual Check: The bbox `[950, 200, 970, 800]` covers the vertical scrollbar track/slider area on the right edge.
- Context Check: User wants footer info ("Legal"). Current view is "Homepage" top. Target is off-screen.
- Derivation: We need to move down. Clicking content won't work. Interacting with the scrollbar is needed.
</think>
<inference>
The possible region `[950, 200, 970, 800]` highlights the vertical scrollbar interface on the right edge of the screen. Since the user's target information ('Legal' section) typically resides in the page footer and is currently not visible, navigation downwards is required. Utilizing this scrollbar control is the most effective mechanism to traverse the page content and reveal the bottom section. Therefore, performing a drag or click action here is logical.
</inference>
<finish>Generation finished.</finish>

## IMPORTANT REMINDER: 
Double-check that your response ends with closing tag. Do not leave the XML structure open.
\end{tcblisting}


\end{document}